\PassOptionsToPackage{numbers,sort&compress}{natbib}
\PassOptionsToPackage{dvipsnames,table}{xcolor}
\documentclass{article}

\usepackage[preprint]{neurips_2026}

\usepackage{microtype}

\renewcommand{\paragraph}[1]{\vspace{.5em}\noindent\textbf{#1.}}

\usepackage{pifont}
\newcommand{\cmark}{\textcolor{ForestGreen}{\ding{51}}}
\newcommand{\xmark}{\textcolor{BrickRed}{\ding{55}}}
\newcommand{\pmark}{\textcolor{Orange}{\ding{119}}}

\usepackage{listings}
\lstdefinestyle{prompt}{basicstyle=\ttfamily\scriptsize, breaklines=true, breakatwhitespace=true,
  columns=fullflexible, keepspaces=true, frame=single, framesep=3pt,
  xleftmargin=3.4pt, xrightmargin=3.4pt, aboveskip=6pt, belowskip=6pt}

  \usepackage[table]{xcolor}

\usepackage[utf8]{inputenc}
\usepackage[T1]{fontenc}
\usepackage{hyperref}
\hypersetup{hidelinks}
\usepackage{xurl}
\usepackage{booktabs}
\usepackage{amsfonts}
\usepackage{amssymb}
\usepackage{pifont}
\usepackage{graphicx}
\usepackage{listings}
\usepackage{microtype}
\usepackage{xcolor}
\usepackage{amsmath}
\usepackage[nameinlink,capitalise,noabbrev]{cleveref}
\usepackage{subcaption}
\usepackage{tcolorbox}
\tcbuselibrary{skins}
\usepackage{fontawesome5}
\usepackage{xspace}

\providecommand{\etal}{\emph{et al}.\@\xspace}

\definecolor{ncmetabg}{HTML}{F1F4F7}
\definecolor{ncmetaedge}{HTML}{DCE6F5}
\definecolor{ncmetablue}{HTML}{1877F2}
\definecolor{ncapricot}{HTML}{F7EBDD}

\title{Towards Open-World Video World Models:\texorpdfstring{\\}{ }A Benchmark for Scene and Object Consistency and Training-Free 3D Guidance}

\author{%
  \bfseries
  Amol Harsh$^{1}$, Jean Lahoud$^{1}$, Rao Muhammad Anwer$^{1,2}$, Hisham Cholakkal$^{1}$,\\
  \bfseries
  Vineeth N Balasubramanian$^{3}$, Salman Khan$^{1,4}$, Fahad Shahbaz Khan$^{1,5}$ \\[4pt]
  \normalfont
  $^{1}$Mohamed bin Zayed University of Artificial Intelligence \quad
  $^{2}$Aalto University \\
  $^{3}$Microsoft Research India \quad
  $^{4}$Australian National University \quad
  $^{5}$Link\"{o}ping University
}

\makeatletter
\newcommand{\maketitleboxed}[1]{%
  \par
  \begingroup
    \renewcommand{\thefootnote}{\fnsymbol{footnote}}
    \renewcommand{\@makefnmark}{\textsuperscript{\@thefnmark}}
    \long\def\@makefntext##1{%
      \parindent 1em\noindent
      \hbox to 1.8em{\hss $\m@th ^{\@thefnmark}$}##1%
    }
    \thispagestyle{empty}%
    \begin{tcolorbox}[
      enhanced,
      colback=ncmetabg,
      colframe=ncmetaedge,
      boxrule=0.35pt,
      arc=12pt,
      left=0.55cm, right=0.55cm, top=0.45cm, bottom=0.4cm,
      interior style={shade, shading angle=315,
        left color=white!96!ncmetabg,
        right color=ncmetablue!4!ncapricot!8!ncmetabg},
      before skip=0pt, after skip=0.4em,
      grow to left by=1.5pt, grow to right by=1.5pt,
    ]
      \centering
      {\LARGE\bf \@title\par}%
      \begin{tabular}[t]{c}\bf\rule{\z@}{24\p@}\@author\end{tabular}\par
      \vskip 0.12in
      {\small
        \textcolor{black}{\faGithub}\enspace\textbf{Code:}\enspace
        \href{https://github.com/AmolHarsh/open-world-wm}{\textcolor{ncmetablue}{\texttt{github.com/AmolHarsh/open-world-wm}}}\\[3pt]
        \textcolor{cyan!60!blue}{\faGlobeAmericas}\enspace\textbf{Project Page:}\enspace
        \href{https://amolharsh.github.io/open-world-wm/}{\textcolor{ncmetablue}{\texttt{amolharsh.github.io/open-world-wm}}}\\[3pt]
        \textcolor{orange!90!yellow}{\faDatabase}\enspace\textbf{Dataset:}\enspace
        \href{https://huggingface.co/datasets/amolharsh/OpenWorldWM_Dataset}{\textcolor{ncmetablue}{\texttt{huggingface.co/datasets/amolharsh/OpenWorldWM\_Dataset}}}%
      \par}
      \vskip 0.14in
      \begingroup
        \leftskip=1.5em \rightskip=1.5em \parfillskip=0pt plus 1fil
        \centerline{\large\bf Abstract}\vspace{0.6ex}
        \small #1\par
      \endgroup
    \end{tcolorbox}%
    \@thanks
    \@notice
  \endgroup
  \let\maketitle\relax
  \let\thanks\relax
}
\makeatother

\newcounter{mainpages}
\newcommand{\maketitlesupplementary}{%
  \setcounter{page}{\value{mainpages}}%
  \begin{center}
    {\LARGE\bfseries Supplementary Material of\\[0.2em]
    Towards Open-World Video World Models:\\[0.2em]
    A Benchmark for Scene and Object Consistency\\[0.2em]
    and Training-Free 3D Guidance\par}
  \end{center}
  \vspace{1.5em}\suppressfloats[t]}

\begin{document}
\maketitleboxed{\renewenvironment{abstract}{}{}\begin{abstract}
Video world models are increasingly explored as simulators for robotics, autonomous driving, and content creation. In such scenarios, they must generate plausible scene appearances from previously unseen viewpoints, while preserving the identity of objects as the camera moves. This capability is particularly challenging in open-world environments, where objects may differ substantially from those encountered during training. However, whether current world models preserve scene and object consistency equally well for familiar and unfamiliar inputs remains largely unexplored. To address this question, we introduce a benchmark that pairs familiar objects drawn from the training data of every model we test, with unfamiliar objects whose input images we verify to be far from the models’ camera-control training data. Each model orbits the camera 360$^\circ$ around the object from a single input image and caption. We evaluate the generated views using two complementary metrics. Reference-View Fidelity (RVF) compares generated views against ground-truth images, whereas Expected-View Fidelity (EVF) assesses consistency against predefined expectations without requiring ground-truth references. Our evaluation reveals a substantial familiarity gap. Across five open-weight models, the background is preserved in 90\% of reached views but the object in only 38\%, thereby highlighting a fundamental discrepancy between scene and object consistency. Moreover, familiar objects outperform unfamiliar ones by 13.9 points and 16.8 points on RVF and EVF, respectively. We further propose a training-free 3D guidance method that synthesizes the unseen views, lifts them to a 3D asset, and uses it to condition each model. Across more than 100 flagged failure cases, our approach improves RVF from 26.3 to 59.2 and EVF from 29.9 to 76.4, while narrowing the familiarity gap from 13.9 to 4.8 RVF and from 16.8 to 2.6 EVF points. 
We hope our simple and effective training-free guidance approach will serve as a solid baseline and help ease future research in open-world video world models. 
Our benchmark and code are publicly available.
\end{abstract}}
\suppressfloats[t]

\begin{figure}[!ht]
  \centering
  \setlength{\unitlength}{0.0020202\linewidth}%
  \includegraphics[width=\linewidth,height=0.386545\linewidth,trim=0mm 1mm 0mm 0.5mm,clip]{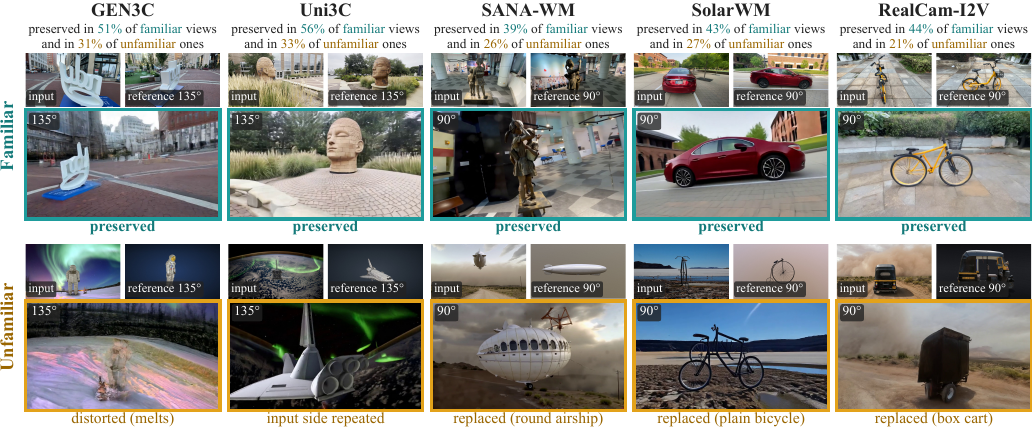}%
  \begin{picture}(0,0)\small\setlength{\fboxsep}{0.8pt}
    \put(-436.07,185.04){\makebox[0pt]{\colorbox{white}{\textbf{GEN3C}~\cite{ren2025gen3c}}}}
    \put(-338.72,185.04){\makebox[0pt]{\colorbox{white}{\textbf{Uni3C}~\cite{cao2025uni3c}}}}
    \put(-241.38,185.04){\makebox[0pt]{\colorbox{white}{\textbf{SANA-WM}~\cite{zhu2026sanawm}}}}
    \put(-144.04,185.04){\makebox[0pt]{\colorbox{white}{\textbf{SolarWM}~\cite{huang2026solarwm}}}}
    \put(-46.69,185.04){\makebox[0pt]{\colorbox{white}{\textbf{RealCam-I2V}~\cite{li2025realcami2v}}}}
  \end{picture}
  \caption{\textbf{
  Video world models preserve familiar objects more often than unfamiliar ones.
  }
  Each column shows one model on a familiar object from the model's training data (top), and on an unfamiliar object (bottom).
  Small images show the input image and the ground-truth view from the same angle.
  Percentages give the fraction of reached views in which the object is preserved.
  Across the five models, preserving an object’s identity on its unseen sides depends on familiarity: unfamiliar objects lose their identity more often, being replaced by a different object, repeated from the input side, or distorted.
  }
  \label{fig:teaser}
\end{figure}
\section{Introduction}
\label{sec:intro}
World models aim to simulate how the world looks and changes~\cite{li2025from,parkerholder2025genie,nvidia2025cosmos}.
Camera-controlled video world models do this from a single image: given a camera trajectory, they generate the video the camera would record~\cite{ren2025gen3c}.
Whenever the camera reveals content that the input does not show, the model has to generate it from what it learned during training. The unseen sides of an object are a clear example, since they must belong to the same object: a red car seen from behind should still be the same red car when seen from the front.
One of the hardest camera paths involves orbiting an object, which is important wherever world models are used as simulators, such as in robotics, driving, and 3D content creation.

In the open world, many objects that a world model encounters lie outside its training distribution: rare objects, unusual designs, or objects in unexpected settings.
Open-set and open-world recognition study how models handle such inputs~\cite{scheirer2013toward,bendale2015towards,joseph2021towards}, but the question has received little attention for generative world models.
For a familiar object, the model may have observed its unseen sides during training; for an unfamiliar one, it has to infer them.
We therefore ask two questions:
\textit{(i)}
Do video world models preserve object identity when the camera reveals unseen sides?
\textit{(ii)}
Do they preserve objects from their training distribution better than out-of-distribution ones?
Existing benchmarks cannot answer these questions. They compare generated frames with each other, with the input image, or with text, but none evaluates the revealed sides against ground truth or separates test cases by their distance to the training data (\cref{tab:benchmarks}).

In this paper, we introduce a benchmark that answers both questions.
It contains 40 objects: 20 familiar objects from DL3DV~\cite{ling2024dl3dv10k}, a dataset in the training data of every model we test, and 20 unfamiliar objects, rare objects in unusual scenes whose input images we verify to be far from the models' camera-control training data.
Five open camera-controlled models generate a 360$^\circ$ orbit around each object, starting from one input image and its caption; with two random seeds, this gives 400 videos.
 We evaluate the views at 45$^\circ$, 90$^\circ$, 135$^\circ$ and 180$^\circ$ with two VLM-based metrics: RVF compares each view with a ground-truth view from the same angle, and EVF checks it against an expectation of what should be visible, written in advance from the input image and caption.
Across models, the background is preserved in 90\% of the reached views but the object in only 38\% (\cref{fig:teaser}).
Background preservation does not depend on familiarity, whereas object preservation does: familiar objects score higher for every model and at every angle, by 13.9 RVF and 16.8 EVF points on average.
Standard embedding-based metrics, such as those in VBench~\cite{huang2024vbench}, do not capture this gap.

We also propose a method to address this failure without retraining.
We use our proposed EVF metric, which needs no ground-truth view, to first flag the videos in which the object is lost.
For each flagged video, an image generator~\cite{googledeepmind2025gemini3proimage} synthesizes side and back views of the object from the input image and caption,
TRELLIS~\cite{xiang2025structured} lifts them to a 3D asset, and renders of this asset guide the video model through its existing conditioning, such as the 3D cache of GEN3C \cite{ren2025gen3c}.
On the 137 flagged videos, this improves RVF from 26.3 to 59.2 and EVF from 29.9 to 76.4, with significant gains for every model, and narrows the familiarity gap for all five models.

\begin{table*}[t]
  \centering
  \caption{\textbf{
  Comparison with existing benchmarks for video generation and world models.
  }
  \textit{Unseen sides}: the camera reveals parts of the object not visible in the input.
  \textit{GT reference}: revealed views are compared with ground-truth images.
  \textit{Object identity}: the benchmark tests whether a specific object instance is preserved.
  \textit{Familiar vs. unfamiliar}: test cases are split by their distance to the training data.
  \textit{Training-free Method }: a training-free improvement is proposed and evaluated. 
  Unlike prior benchmarks, ours covers all five aspects, and it alone compares revealed views with ground truth and separates objects by their familiarity to the training data.
  \cmark~yes, \pmark~partly, \xmark~no.}
  \label{tab:benchmarks}
  \footnotesize
  \setlength{\tabcolsep}{4pt}
  \begin{tabular}{@{}llccccc@{}}
    \toprule
    Benchmark & Venue &
    Unseen sides & GT reference & Object identity & 
    \begin{tabular}{@{}c@{}}Familiar vs.\\unfamiliar\end{tabular}  & 
    Training-free Method\\
    \midrule
    VBench~\cite{huang2024vbench} & CVPR'24 & \xmark & \xmark & \pmark & \xmark & \xmark \\
    \rowcolor{gray!12} 
    VBench-2.0~\cite{zheng2025vbench} & arXiv'25 & \xmark & \xmark & \pmark & \xmark & \xmark \\
    WorldScore~\cite{duan2025worldscore} & ICCV'25 & \xmark & \xmark & \pmark & \xmark & \xmark \\
    \rowcolor{gray!12}
    WorldModelBench~\cite{li2025worldmodelbench} & NeurIPS'25 & \xmark & \xmark & \pmark & \xmark & \xmark \\
    4DWorldBench~\cite{lu20264dworldbench} & CVPR'26 & \pmark & \xmark & \pmark & \xmark & \xmark \\
    \rowcolor{gray!12}
    StEvo-Bench~\cite{ma2026out} & ECCV'26 & \xmark & \xmark & \pmark & \xmark & \xmark \\
    WRBench~\cite{lu2026current} & arXiv'26 & \xmark & \xmark & \pmark & \xmark & \xmark \\
    \rowcolor{gray!12}
    PlayWorld~\cite{ding2026playworld} & arXiv'26 & \pmark & \xmark & \cmark & \xmark & \xmark \\
    Tailor-Bench~\cite{li2026trimming} & NeurIPS'26 & \xmark & \xmark & \pmark & \pmark & \xmark \\
    \midrule
    \multicolumn{7}{@{}l}{\emph{Concurrent work}} \\
    \rowcolor{gray!12}
    HappyWorld-Bench~\cite{bai2026happyworld} & arXiv'26 & \pmark & \xmark & \cmark & \xmark & \xmark \\
    WROP~\cite{zhang2026training} & arXiv'26 & \xmark & \xmark & \pmark & \xmark & \xmark \\
    \rowcolor{gray!12}
    Orbia~\cite{lu2026orbia} & arXiv'26 & \cmark & \xmark & \pmark & \xmark & \xmark \\
    EvoWorld-Bench~\cite{bie2026evoworld} & arXiv'26 & \xmark & \xmark & \cmark & \xmark & \pmark \\
    \rowcolor{gray!12}
    WanderBench~\cite{li2026wanderbench} & arXiv'26 & \pmark & \xmark & \cmark & \xmark & \cmark \\
    \midrule
    \textbf{Ours} & -- & \cmark & \cmark & \cmark & \cmark & \cmark \\
    \bottomrule
  \end{tabular}
\end{table*}

In summary, our contributions are:
\begin{itemize}
  \item
  We introduce an open-world benchmark for object identity on unseen views, with 40 objects (20 familiar objects from a dataset in the models' training data and 20 verified unfamiliar ones), ground-truth views from 45$^\circ$ to 180$^\circ$, and 400 videos from five open-weight camera-controlled models.
  \item We propose two metrics, a reference-based one (RVF) and a reference-free one (EVF), and validate them against human ratings. Unlike embedding-based metrics, both detect the familiarity gap.
  \item We show that current models preserve the background but often lose the object, and that familiar objects are preserved better than unfamiliar ones for every model, under both metrics, and at every angle.
  \item We present a training-free 3D guidance method that synthesizes the unseen sides, lifts them to a 3D asset, and guides each model with it; it substantially improves the failing videos in every model and narrows the familiarity gap in all five.
\end{itemize}
\section{Related Work}
\label{sec:related}

We review prior work on evaluating video world models, generalization beyond training data, generating unseen views, object identity and 3D guidance, and vision-language judges.
\cref{tab:benchmarks} compares our benchmark with recent ones.

\paragraph{Evaluating video generation and world models}
Benchmarks such as VBench~\cite{huang2024vbench,huang2026vbench} and T2V-CompBench~\cite{sun2025t2vcompbench} score visual quality, motion and prompt following.
VBench-2.0~\cite{zheng2025vbench} and WorldModelBench~\cite{li2025worldmodelbench} add physical laws such as gravity.
WorldScore~\cite{duan2025worldscore} adds camera control and 3D consistency, and 4DWorldBench~\cite{lu20264dworldbench} covers 3D and 4D world generators.
The Camera Movement Benchmark~\cite{rapidata2026camera} ranks models by human preference on whether they follow a camera move given in words.
MEt3R~\cite{asim2025met3r} checks that generated views agree with each other, not with the real object.
Memory benchmarks test whether a scene remains consistent when the camera returns~\cite{lu2026orbia,lian2026loopnav,bai2026happyworld}.
They also check whether a hidden object is still there when uncovered~\cite{zhang2026training}, and whether events go on while the camera looks away, such as ice melting~\cite{ma2026out,lu2026current,bie2026evoworld,chen2026memobench}.
Others test world models in closed loop with an agent~\cite{ding2026playworld,zhang2026world}.
Only a few include object-centric orbits.
Orbia~\cite{lu2026orbia} checks the surfaces first seen during its orbit only against the model's own views of them.
HappyWorld-Bench~\cite{bai2026happyworld} orbits objects only in generated 3D scenes, with no reference for their unseen sides, and EvoWorld-Bench~\cite{bie2026evoworld} leaves orbits untested.
WanderBench~\cite{li2026wanderbench} starts from a recorded video and also has no reference for the parts the video never shows.
Most of them assess object identity only indirectly, e.g., through frame similarity or the presence of a named object, and none evaluates revealed sides against ground truth or splits test cases by their distance to the training data.

\paragraph{Open-world and out-of-distribution generalization}
Open-set recognition marks inputs from classes unseen in training as unknown~\cite{scheirer2013toward}.
Open-world recognition also learns these classes once they are labeled~\cite{bendale2015towards,joseph2021towards}.
Diffusion models can copy their training images~\cite{somepalli2023diffusion,carlini2023extracting}, and with enough data they generalize to new images of the same kind~\cite{kadkhodaie2024generalization}.
Video models trained on simulated physics fail outside their training distribution and imitate the closest training example~\cite{kang2025how}.
Image classifiers misclassify familiar objects in unusual poses~\cite{alcorn2019strike}, and image--text models do poorly on concepts rare in their pretraining data~\cite{udandarao2024no}.
The closest work, Tailor-Bench~\cite{li2026trimming}, shows that image and video generators depict tool use less well with an unusual substitute tool.
However, its usual and unusual cases are chosen by the authors, not measured on the models' training data.
Models thus depend on their training data, but these works do not test whether a video world model preserves the identity of an object as the camera reveals its unseen sides.

\begin{figure*}[t]
  \centering
  \includegraphics[width=\textwidth]{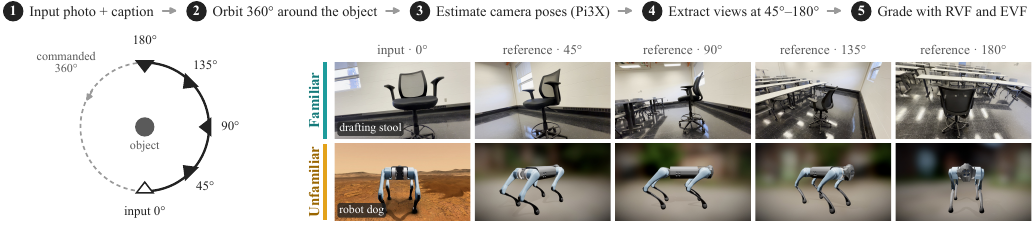}
  \caption{
\textbf{Overview of our proposed benchmark.} Given an input image and caption, each model is commanded to orbit 360$^\circ$ around the object. We estimate the camera poses of the generated video with Pi3X \cite{pi3x2025}, extract the views at 45$^\circ$, 90$^\circ$, 135$^\circ$, and 180$^\circ$, and grade them with RVF and EVF (\cref{sec:judges}).
\textit{Right}: input and ground-truth views for a familiar (drafting stool) and an unfamiliar (robot dog) object.
}
  \label{fig:pipeline}
\end{figure*}

\paragraph{Generating unseen views}
Novel view synthesis shows an object or a scene from new camera positions.
Zero-1-to-3~\cite{liu2023zero1to3} changes the viewpoint of an object from one image, and SV3D~\cite{voleti2024sv3d} adapts a video model to orbit around it. Both score their new views against ground-truth renders of objects outside their training data, so neither compares familiar with unfamiliar objects.
ZeroNVS~\cite{sargent2024zeronvs}, CAT3D~\cite{gao2024cat3d}, Stable Virtual Camera~\cite{zhou2025stable} and ViewCrafter~\cite{yu2025viewcrafter} extend this to whole scenes.
Video world models stay consistent over long camera trajectories by remembering what they generated.
Voyager~\cite{huang2025voyager} caches its generated 3D points, and VMem~\cite{li2025vmem} retrieves past views by the surfaces they show.
Others keep a 3D map~\cite{zhou2025learning} or a written record of objects and their states~\cite{yang2026oneira}.
While these methods keep new views consistent with the input and earlier views, a side seen for the first time must still be guessed from training.

\paragraph{Object identity and 3D guidance}
Other methods preserve object identity by giving the video model more information about it.
ConsID-Gen~\cite{wu2026considgen} adds extra views of the object to the first frame, and MoCa~\cite{cheng2026moca} guides all frames with the same vision-language features.
Others guide the model with the object's 3D shape.
Diffusion as Shader~\cite{gu2025diffusion} conditions on moving 3D points, which can be rendered from a mesh.
Wang~\etal~\cite{wang2026towards} guide orbit videos with features from a 3D generative model.
Real2SAM2Real~\cite{wu2026real2sam2real} lifts the input image into a complete 3D mesh and guides the video with normal maps rendered from it.
All five train or fine-tune the video model, while WorldForge~\cite{song2026taming} needs no training and steers it at generation time to follow a camera trajectory.
World in World~\cite{song2026world} is also training-free and guides newly exposed parts with renders of their 3D shape, but it starts from an existing video.
These methods show that extra information about the object helps, but none of them adds the unseen sides of an object without retraining, starting from a single image.

\paragraph{Vision-language models as judges}
Language and vision-language models now grade the outputs of other models.
Strong LLM judges agree with humans about as often as humans agree with each other, but have biases such as favoring longer answers~\cite{zheng2023judging}.
Multimodal judges agree with humans when comparing two outputs, but much less when scoring one alone~\cite{chen2024mllm}.
VQAScore~\cite{lin2024evaluating} asks a question-answering model whether an image shows its prompt, and VideoScore~\cite{he2024videoscore} is trained on human ratings of generated videos.
World-model benchmarks such as WorldModelBench~\cite{li2025worldmodelbench} and PlayWorld~\cite{ding2026playworld} also use vision-language judges.
These judges check a video against its prompt or its earlier frames, or rate its quality.
However, they do not compare a newly revealed side with a ground-truth view.

\section{Benchmark}
\label{sec:benchmark}

Our benchmark tests whether a video world model preserves the identity of an object when the camera reveals its unseen sides, and whether this depends on the object being part of the model’s training distribution.
An overview of the benchmark construction is shown in \cref{fig:pipeline}.

\subsection{Task and protocol}
\label{sec:task}

\paragraph{Task definition}
We define the orbit test as follows.
A model receives one input image of an object and a caption of about 100-150 words, and is commanded to orbit the camera 360$^\circ$ around the object.
The caption also describes the unseen sides in words (\cref{sec:objects}).
We take the views at 45$^\circ$, 90$^\circ$, 135$^\circ$ and 180$^\circ$ from the start, where the camera shows sides of the object that the input image does not show.
In total, we benchmark 400 videos and evaluate 1,600 views.
At each view, the model must (i) preserve the identity of the object and (ii) preserve the background. \cref{fig:pipeline} shows each step of the test.

\paragraph{Camera pose estimation}
Since models do not always follow the commanded trajectory, we estimate the camera pose of every generated frame with Pi3X~\cite{wang2026pi3,pi3x2025}, and for each target angle, take the first frame at which the camera reaches it.
We manually verify every view that the estimator reports as unreached.
If the camera truly stops short of the angle, the view scores 0.
If the estimator fails instead, as in space and sky scenes, we take the frame at which the commanded trajectory reaches the angle.
We also manually correct the few frames with clearly wrong pose estimates.
In all, it changed 53 of the 1,600 views.
Without the check, the gaps of \cref{sec:gap} would be larger, 14.9 instead of 13.9 points on RVF and 17.8 instead of 16.8 on EVF.

\paragraph{Scores}
Each view is graded by the two metrics described in \cref{sec:judges}.
A video's score is the mean of its four views, an object's score is the mean of its videos, and every score is reported as a percentage of its maximum.

\subsection{Objects: familiar and unfamiliar}
\label{sec:objects}

An object is familiar when it comes from a dataset in the training data of all five models (\cref{sec:models}).
It is unfamiliar when its input image is far from the images in that training data.
The benchmark has 20 objects of each kind.

\paragraph{Familiar objects}
The familiar objects come from DL3DV~\cite{ling2024dl3dv10k}, the only dataset in the training data of all five models.
We manually went through all of its videos and picked the 20 that orbit one free-standing object and show the whole object at every reference angle.
This requires a video to cover at least half an orbit, from $0^\circ$ to $180^\circ$.
These are all the DL3DV videos that meet these conditions.
Each familiar object is the subject of one of these videos, and its input image is a frame of that video.

\paragraph{Unfamiliar objects}
For the unfamiliar group, we tried 27 3D models from Sketchfab and the Smithsonian's 3D collection, and real captures from Tanks and Temples~\cite{knapitsch2017tanks}.
We chose 20 objects that pass the familiarity test below.
One is the Truck captured in Tanks and Temples, and the other 19 are 3D models.
Snapshots of each 3D model are taken in its online viewer, from the input view and from the four reference angles.
Gemini 3 Pro Image~\cite{googledeepmind2025gemini3proimage} then places each input snapshot into a real background photo.
It is told to fit the background to the snapshot's camera and horizon and to leave the object as it is.
We manually checked every result to make sure the object is unchanged.
SANA-WM draws all 80 first frames of its own benchmark with the same image model~\cite{zhu2026sanawm}.
SolarWM also tests on frames made with GPT Image 2 and Krea~\cite{huang2026solarwm}.
Here Gemini only blends a given snapshot into a given photo and never invents the object.

\paragraph{The familiarity test}
We test each unfamiliar input image against the training data at the image level, with DINOv2-L~\cite{oquab2024dinov2} features.
We embed 526,657 frames from the training data of the five models, one per video or scene.
An image's distance is its mean cosine distance to the 10 nearest of these frames.
The image counts as unfamiliar only when this distance is above the 95th percentile of the same distance for the training frames.
All 20 unfamiliar images pass, with a median at the 99.5th percentile and none below the 97th.
The base video models were also pretrained on large image and video collections that are not public, which may contain the unfamiliar objects.
Familiar and unfamiliar therefore refer to the camera-control training data only.

\paragraph{Reference views}
Each object has a reference view at $45^\circ$, $90^\circ$, $135^\circ$ and $180^\circ$, the views the models must produce.
For familiar objects, these are frames of the same DL3DV video, picked with the dataset's camera poses and checked manually.
For the 19 objects made from 3D models, they are snapshots in the same viewer, and the Truck uses frames of its own capture.

\paragraph{Captions}
Each object also has a caption of 104 to 147 words, which the models receive with the input image.
Qwen3-VL-32B~\cite{bai2025qwen3vl} writes it from three images, the input image, a side view and the view from the opposite side.
It is told that the video model sees only the input image.
The caption must therefore describe the unseen sides in words.
Both groups use the same model and prompt.

\subsection{Models}
\label{sec:models}

A model can take our test only when it meets five requirements.
Its weights must be public, so that it can be run on our objects.
It must start from one input image and take a camera pose for every frame, as the task of \cref{sec:task} requires.
The data that trained its camera control must come from public datasets, so that the familiarity test of \cref{sec:objects} can compare input images with it.
Finally, this data must include DL3DV, so that the familiar objects come from data that every model was trained on.
Several public datasets film scenes or objects from many sides for 3D vision, such as CO3D~\cite{reizenstein2021common} and uCO3D~\cite{liu2025uncommon}.
Of these, DL3DV is the one that the most models in \cref{tab:models} train on, 7 of the 14.
Its videos that orbit single objects supply both the familiar objects and their reference views.

\paragraph{Model selection}
\cref{tab:models} checks 14 recent camera-controlled video and world models against these requirements.
Five meet all of them, GEN3C~\cite{ren2025gen3c}, Uni3C~\cite{cao2025uni3c}, RealCam-I2V~\cite{li2025realcami2v}, SANA-WM~\cite{zhu2026sanawm} and SolarWM~\cite{huang2026solarwm}.
Of the other nine, four meet every requirement except DL3DV, so none of the familiar objects is familiar to them.
Three of these four learn the camera from RealEstate10K~\cite{zhou2018stereo} alone, which films walks through homes.
Three more train partly on data that is not public, so an input image cannot be shown to be far from it.
The last two take keyboard and mouse actions instead of a camera trajectory.
Closed systems such as Genie~3~\cite{parkerholder2025genie} release no weights, so the table lists open models only.

\paragraph{Camera conditioning}
The rows of \cref{tab:models} fall into three groups by how the model is told where the camera goes.
In the first group, the input image is lifted into 3D points with estimated depth.
These points are rendered from each camera position on the trajectory, and the model generates the video conditioned on the renders.
In the second group, the model takes each frame's camera pose as input and must generate every view without explicit geometry.
In the third group, keyboard and mouse actions replace the camera trajectory, as in a video game.
The five models cover both groups that accept a camera trajectory.
GEN3C and Uni3C are conditioned on rendered previews, while RealCam-I2V, SANA-WM and SolarWM take per-frame camera poses as input.
They also build on four different base models, Cosmos~\cite{nvidia2025cosmos}, Wan~\cite{wan2025wan}, CogVideoX~\cite{yang2025cogvideox} and SANA-Video~\cite{chen2026sanavideo}.

\paragraph{Checkpoints}
We run the released checkpoint of each model.
For GEN3C, this is the model built on Cosmos, and for SolarWM, the 5B model built on Wan~2.2.
For RealCam-I2V, it is the model built on CogVideoX~1.5 and trained on the public RealCam-Vid set, which includes DL3DV.
The supplement lists the checkpoint and settings of every model.

\begin{table}[t]
  \centering
  \caption{\textbf{The five requirements of our test, checked on 14 camera-controlled video and world models.}
  Rows are grouped by how the model is told where the camera goes.
  The columns ask whether the weights are public, whether the model starts from one image, whether it takes a camera pose for every frame, whether the data that trained its camera control comes from public datasets, and whether that data includes DL3DV.
  Bold rows are the five models we test.
  \cmark~yes, \xmark~no, ?~not stated.}
  \label{tab:models}
  \small
  \setlength{\tabcolsep}{4pt}
  \begin{tabular}{@{}l*{5}{>{\centering\arraybackslash}p{1.5cm}}@{}}
    \toprule
    Model & Weights & Image & Path & Data & DL3DV \\
    \midrule
    \multicolumn{6}{@{}l}{\emph{Rendered preview}} \\
    \textbf{GEN3C}~\cite{ren2025gen3c} & \cmark & \cmark & \cmark & \cmark & \cmark \\
    \rowcolor{gray!12}
    \textbf{Uni3C}~\cite{cao2025uni3c} & \cmark & \cmark & \cmark & \cmark & \cmark \\
    VerseCrafter~\cite{zheng2026versecrafter} & \cmark & \cmark & \cmark & \cmark & \xmark \\
    \midrule
    \multicolumn{6}{@{}l}{\emph{Camera pose}} \\
    \rowcolor{gray!12}
    \textbf{RealCam-I2V}~\cite{li2025realcami2v} & \cmark & \cmark & \cmark & \cmark & \cmark \\
    \textbf{SANA-WM}~\cite{zhu2026sanawm} & \cmark & \cmark & \cmark & \cmark & \cmark \\
    \rowcolor{gray!12}
    \textbf{SolarWM}~\cite{huang2026solarwm} & \cmark & \cmark & \cmark & \cmark & \cmark \\
    CamI2V~\cite{zheng2024cami2v} & \cmark & \cmark & \cmark & \cmark & \xmark \\
    \rowcolor{gray!12}
    CameraCtrl~\cite{he2025cameractrl} & \cmark & \cmark & \cmark & \cmark & \xmark \\
    MotionCtrl~\cite{wang2024motionctrl} & \cmark & \cmark & \cmark & \cmark & \xmark \\
    \rowcolor{gray!12}
    DreamX-World~\cite{dreamx2026dreamxworld} & \cmark & \cmark & \cmark & \xmark & \cmark \\
    HY-World 1.5~\cite{sun2026worldplay} & \cmark & \cmark & \cmark & \xmark & \cmark \\
    \rowcolor{gray!12}
    LingBot-World~\cite{robbyant2026advancing} & \cmark & \cmark & \cmark & \xmark & ? \\
    \midrule
    \multicolumn{6}{@{}l}{\emph{Keyboard and mouse}} \\
    Matrix-Game 2.0~\cite{he2025matrixgame} & \cmark & \cmark & \xmark & \xmark & \xmark \\
    \rowcolor{gray!12}
    Yume 1.5~\cite{mao2026yume15} & \cmark & \cmark & \xmark & \xmark & \xmark \\
    \bottomrule
  \end{tabular}
\end{table}

\subsection{Metrics}
\label{sec:judges}

Two metrics grade every view, and both ask whether the object is still the same object.
In both metrics, the judge describes what it sees before it scores, so that every score rests on named parts rather than an overall impression.

\paragraph{Reference-view fidelity (RVF)}
RVF compares the object in the generated view with the object in the reference view.
The judge first describes the reference view in its own words, with each main part, its count and its position.
It also names the side that faces the camera, from front, front quarter, side, back quarter and back.
It then describes the generated view afresh in the same way and checks that no main part is doubled, merged, twisted, broken or melted.
Next, it sorts the parts into those both images show, those only the reference shows and those only the view shows.
Every difference is listed as major or minor before the score is given.
Major differences include a wrong kind of object, a missing, added or broken main part, a wrong material or color, and a wrong side.
On its 0 to 16 scale, one major difference gives 4 or 5, and 11 or more requires every main part.
The judge ignores the ground, the background and the light, and focuses only on the main object in the center.

\paragraph{Expected-view fidelity (EVF)}
EVF grades a view without any reference view, in two steps.
First, an expectation is written for every object from its input image and caption.
For each angle, this rubric states which side should face the camera and which main parts must or must not be visible, and where.
It also notes the kind of object, its look, the count of each repeated part and whether its two ends look alike.
Every expectation was checked against the object's reference views and then kept fixed for every model and seed.
All expectations and background descriptions are released with the benchmark.
Second, the judge describes the generated view and checks it against the expectation point by point.
It scores the object from 0 to 8, where one major difference gives 5.
For objects whose two ends look alike, a view at $135^\circ$ or $180^\circ$ may match the input image without penalty.
A separate call scores the background from 0 to 8, against a description of the background written once from the input image.
The two scores are never added.

\paragraph{Judge model}
The main judge is Qwen3.8-27B~\cite{qwenteam2026qwen38max}, an open-weight model, with greedy decoding and its thinking mode off.
Every model, seed and angle is graded with the same prompts and the same fixed answer format.
Because EVF needs no reference view, it can grade any new video, and \cref{sec:fix} uses it to find the videos that fail.
The prompts of both metrics are released with the benchmark, and the supplement gives their settings.

\label{sec:validation}

\begin{figure*}[t]
  \centering
  \includegraphics[width=\textwidth]{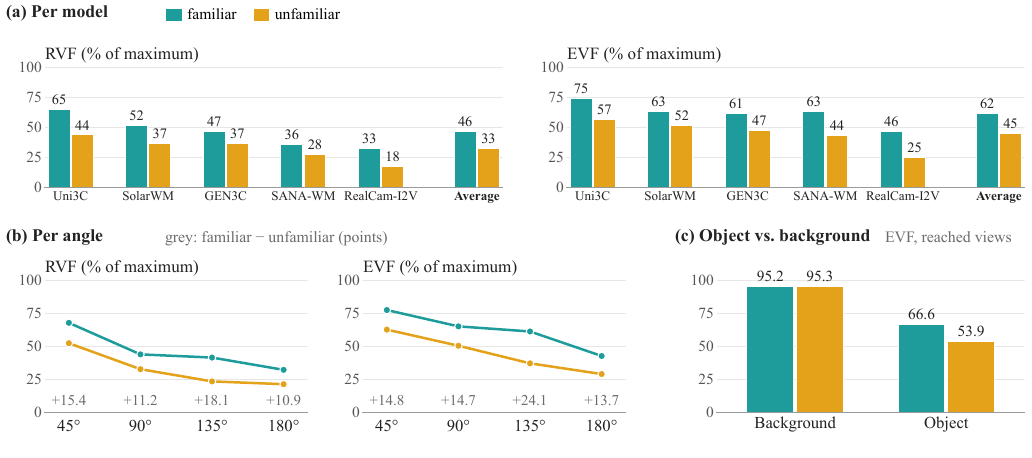}
  \caption{\textbf{Familiar objects are preserved better in every model and at every angle, and the loss lies in the object.}
    Both seeds are combined, and panels (b) and (c) average over all five models.}
  \label{fig:gap}
\end{figure*}

We validate the metrics with a second judge, human ratings study and standard video metrics.

\paragraph{A second judge}
A judge from another model family, Claude Opus 5.5~\cite{anthropic2026opus55}, regraded every view with RVF and with EVF's object call, using the same prompts and images.
It finds the familiarity gap of \cref{sec:gap} in all five models on both metrics, each with $p < 0.005$.
Its pooled gaps are 10.8 points on RVF and 18.0 on EVF.

\paragraph{Agreement with human ratings}
Two annotators rated 290 randomly chosen frames, both against the ground-truth views and against the written expectations.
For the same object made by two models, the annotators and the judge agree on which is better, or that neither is, in 92\% of pairs for both RVF and EVF.
Over the same frames, the Spearman correlation between the annotators and the judge is 0.76 for RVF and 0.70 for EVF.

\paragraph{Standard metrics}
Embedding-based metrics cannot replace RVF and EVF.
On the 200 seed-one videos, VBench~\cite{huang2024vbench} is compared with RVF and EVF by the effect size of familiar against unfamiliar objects.
RVF and EVF separate the two groups strongly, with Cohen's $d$ of 1.16 and 1.59.
VBench's subject consistency barely separates them ($d = 0.09$), and its background consistency and aesthetic quality favor the unfamiliar objects ($d = -1.11$ and $-1.70$).
RealCam-I2V, which rotates the camera the least, ranks last on both metrics but first on VBench's background and overall consistency. WanderBench~\cite{li2026wanderbench} reports the same pattern, where ranking by visual quality favors models that move the camera less.
\section{The Familiarity Gap}
\label{sec:gap}

\begin{table*}[t]
  \centering
  \caption{\textbf{3D guidance in each model.}
  The guide enters each model through the listed input for the listed number of denoising steps.
  Fam.\,+\,unf.\ counts the flagged familiar and unfamiliar videos.
  Scores are percentages of each metric's maximum, before and after guidance.
  The gap compares all 40 videos of each group, with every flagged video at its new score.}
  \label{tab:fix}
  \footnotesize
  \setlength{\tabcolsep}{4pt}
  \begin{tabular}{@{}llcccccc@{}}
    \toprule
     & & & & \multicolumn{2}{c}{Flagged videos} & \multicolumn{2}{c}{Familiarity gap} \\
    \cmidrule(lr){5-6}\cmidrule(lr){7-8}
    Model & Guide input & Steps & Fam.\,+\,unf. & RVF & EVF & RVF & EVF \\
    \midrule
    GEN3C~\cite{ren2025gen3c}           & 3D cache and latents    & 19 of 35 & 7 + 21  & 29.9 $\to$ 69.6 & 32.9 $\to$ 77.7 & 10.3 $\to$ 2.1    & 14.1 $\to$ $-1.6$ \\
    Uni3C~\cite{cao2025uni3c}           & point cloud and latents & 30 of 40 & 2 + 8   & 40.8 $\to$ 68.0 & 39.7 $\to$ 80.6 & 21.3 $\to$ 15.1   & 17.6 $\to$ 11.4 \\
    SANA-WM~\cite{zhu2026sanawm}        & latents                 & 52 of 60 & 4 + 17  & 21.8 $\to$ 53.6 & 22.5 $\to$ 77.7 & 7.9 $\to$ $-2.9$  & 19.7 $\to$ $-1.3$ \\
    SolarWM~\cite{huang2026solarwm}     & latents                 & 3 of 4   & 9 + 10  & 37.4 $\to$ 50.3 & 33.7 $\to$ 73.0 & 14.7 $\to$ 11.2   & 11.2 $\to$ 9.5 \\
    RealCam-I2V~\cite{li2025realcami2v} & scene preview           & 20 of 50 & 20 + 39 & 20.2 $\to$ 57.7 & 28.1 $\to$ 75.8 & 15.2 $\to$ $-1.3$ & 21.6 $\to$ $-4.9$ \\
    \bottomrule
  \end{tabular}
\end{table*}

We now ask whether familiarity changes how well a model preserves the object.
It does, since familiar objects score higher on both metrics, in each of the five models and at each of the four angles.
The loss lies in the object rather than in the background around it.

\paragraph{Measuring the gap}
The gap is the mean score of the 20 familiar objects minus that of the 20 unfamiliar ones, with both seeds combined.
A one-sided bootstrap over objects with 200,000 resamples tests whether familiar objects score higher, and Cohen's $d$ gives the effect size.

\paragraph{Every model preserves familiar objects better}
Over all five models, familiar objects score 46.5 against 32.6 on RVF and 61.8 against 44.9 on EVF.
These gaps of 13.9 and 16.8 points have 95\% intervals of 8.3 to 19.7 and 11.0 to 22.9, with $d = 1.47$ and $1.71$ and $p < 0.001$.
\Cref{fig:gap}a shows the gap in each model separately.
It ranges from 7.9 to 21.3 points on RVF and from 11.2 to 21.6 points on EVF.
Tested in each model separately, all ten gaps are significant with $p < 0.05$.

\paragraph{The gap holds at every angle}
\Cref{fig:gap}b splits the gap by angle.
Familiar objects lead at all four angles, by 10.9 to 18.1 points on RVF and 13.7 to 24.1 on EVF, each with $p < 0.01$.
The camera also falls short more often for unfamiliar objects, reaching $180^\circ$ in 72.5\% of their videos against 81.5\% for familiar ones.
Where the camera does arrive, the unfamiliar object is still generated less faithfully.
On the reached views alone, familiar objects lead by 9.0 to 14.0 points on RVF and 11.3 to 17.9 on EVF, each with $p < 0.05$.

\begin{figure*}[t]
  \centering
  \setlength{\unitlength}{0.0020202\textwidth}%
  \includegraphics[width=\textwidth]{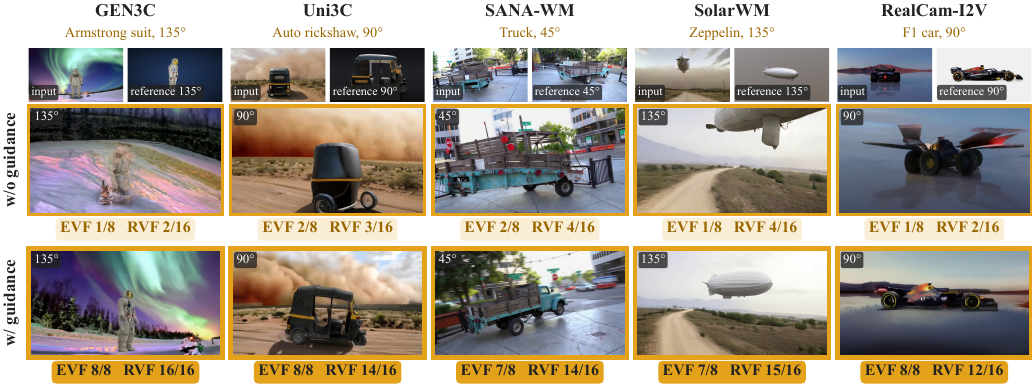}%
  \begin{picture}(0,0)\small\setlength{\fboxsep}{0.8pt}
    \put(-434.76,179.75){\makebox[0pt]{\colorbox{white}{\textbf{GEN3C}~\cite{ren2025gen3c}}}}
    \put(-337.70,179.75){\makebox[0pt]{\colorbox{white}{\textbf{Uni3C}~\cite{cao2025uni3c}}}}
    \put(-240.64,179.75){\makebox[0pt]{\colorbox{white}{\textbf{SANA-WM}~\cite{zhu2026sanawm}}}}
    \put(-143.59,179.75){\makebox[0pt]{\colorbox{white}{\textbf{SolarWM}~\cite{huang2026solarwm}}}}
    \put(-46.52,179.75){\makebox[0pt]{\colorbox{white}{\textbf{RealCam-I2V}~\cite{li2025realcami2v}}}}
  \end{picture}
  \caption{\textbf{3D guidance raises the object score in every model.}
  Each column shows one flagged unfamiliar video at the angle given above it, with its input image and its ground-truth view at that angle.
  Without guidance, the object is distorted or replaced, for example the Armstrong suit melts into the ground and the rickshaw becomes a closed pod.
  EVF scores these views at most 2 of 8, below the 6 that marks a preserved object, and RVF at most 4 of 16.
  With 3D guidance, the unseen side matches the ground-truth view, with EVF at least 7 of 8 and RVF at least 12 of 16.
  The supplement shows additional views.}
  \label{fig:fix}
\end{figure*}

\paragraph{The object is lost, not the background}
On 1,393 views the camera reached, EVF scores the background and the object separately (\cref{fig:gap}c).
The background scores 95.2 for familiar objects and 95.3 for unfamiliar ones, so the models preserve the background equally well.
The object scores 66.6 against 53.9, a gap of 12.7 points with $p < 0.001$.
A score of 6 or more out of 8 counts as preserved.
By that measure, the background is preserved in 89.8\% of these views but the object in only 38.4\%.
\Cref{fig:teaser} shows one familiar object preserved and one unfamiliar object lost for each model.
In these examples, the unfamiliar object is replaced by another object, repeated from its input side or distorted.
Familiarity thus strongly affects whether the object is preserved during the orbit, and \cref{sec:fix} narrows this gap.

\section{Narrowing the Gap}
\label{sec:fix}

We now provide the unseen sides that a model would otherwise have to generate on its own.
3D guidance is meant for unfamiliar objects, which are lost most often, but whether an object is familiar is not known at test time.
It is therefore applied to every video that fails, familiar or not.
RVF needs a ground-truth view of the unseen side, which a user of the model does not have.
EVF needs only the expectation written from the input image and caption, so it can flag a lost object without any reference view.
A 3D asset of the flagged object then guides the model through its own conditioning, with no new training.

\paragraph{Failure detection}
A video is flagged when at least two of its four views either score 2 or less out of 8 on EVF or are never reached.
A score of 2 or less means little or none of the expected object is there, and two such views rule out one stray bad view.
This rule flags 95 of the 200 unfamiliar videos and 42 of the 200 familiar ones.
Every other video keeps its original score, and neither RVF nor the object's group plays a part in the choice.

\paragraph{Training-free 3D guidance}
Gemini 3 Pro Image~\cite{googledeepmind2025gemini3proimage} synthesizes views of the object from $90^\circ$ and $180^\circ$, using the input image and its caption.
TRELLIS~\cite{xiang2025structured} lifts the input image and the two synthesized views to a 3D asset, which is placed where the input image shows the object.
The 3D asset is then rendered along the camera trajectory into the model's own scene without the original object.
This guide video conditions the model's early denoising steps, and the model generates the remaining steps unguided.
\Cref{tab:fix} lists where the guide enters each model and for how many steps.

\paragraph{3D guidance more than doubles the object score}
On the 137 flagged videos, RVF rises from 26.3 to 59.2 and EVF from 29.9 to 76.4.
The RVF gain of about 33 points has a 95\% interval of 26.3 to 39.5 points, and the EVF gain of about 47 points one of 42.1 to 51.0.
Generated again with the other seed and without guidance, the same videos score only 28.9 and 36.8, so a second try does not explain the gain.
On the 62 videos whose camera had already reached every view, RVF still rises from 34.9 to 59.9.
Both metrics score guided videos higher in every model (\cref{tab:fix}), each with $p < 0.04$ in a two-sided Wilcoxon signed-rank test over videos. \Cref{fig:fix} shows one guided video from each model.

\paragraph{The gap narrows in every model}
More unfamiliar videos are flagged, so the unfamiliar group gains more.
Over all 400 videos, with the unflagged ones unchanged, the mean rises from 39.5 to 50.8 on RVF and from 53.4 to 69.3 on EVF.
Familiar objects gain 6.7 points on RVF and 8.8 on EVF, and unfamiliar ones 15.8 and 23.1.
The familiarity gap therefore falls from 13.9 to 4.8 points on RVF and from 16.8 to 2.6 on EVF.
Both drops are significant in a one-sided bootstrap over objects, with $p < 0.001$ on each metric.
The gap narrows in each model on both metrics.
It closes for RealCam-I2V and SANA-WM on both metrics and for GEN3C on EVF.
Providing the unseen sides explicitly thus narrows the familiarity gap without retraining any model.
\newpage
\section{Conclusion}
\label{sec:conclusion}

We study whether video world models preserve an object when the camera orbits to the sides that the input image never showed.
In every evaluated model, familiar objects are preserved far better than unfamiliar ones, on both metrics and at every angle, while the background is preserved equally well. Both metrics agree with human ratings and capture this difference, which embedding-based metrics miss.
Training-free 3D guidance provides the unseen sides, raises the object score in every model and narrows the familiarity gap.
We release the captions, expectations, background descriptions and the 3D assets used for guidance.
\bibliographystyle{plain}
\bibliography{main}

\clearpage
\setcounter{mainpages}{\value{page}}
\appendix
\clearpage
\setcounter{page}{1}
\maketitlesupplementary

\setcounter{section}{0}
\renewcommand{\thesection}{\Alph{section}}
\setcounter{figure}{0}
\renewcommand{\thefigure}{S\arabic{figure}}
\setcounter{table}{0}
\renewcommand{\thetable}{S\arabic{table}}
\renewcommand{\thelstlisting}{S\arabic{lstlisting}}

\section{Model Details}
\label{supp:models}

\paragraph{Implementation details}
\Cref{tab:supp_models} gives the checkpoint and the main settings of each model.
For RealCam-I2V, the checkpoint is the released 50k-step model.
For SolarWM, the release includes a checkpoint for every training stage, and the test uses the last one, the distilled world model.
GEN3C runs with foreground masking on and its guardrail off.
Its prompt upsampler is also off, so the caption reaches the model as written.
Its output shows the rendered preview next to the generated video, and only the generated half is graded.
RealCam-I2V uses a negative prompt in the style of CogVideoX, and Uni3C its default empty one.
All other sampling settings of GEN3C, Uni3C, SANA-WM and SolarWM are the defaults of their released inference scripts.

\begin{table*}[!ht]
  \centering
  \caption{\textbf{Checkpoints and settings of the five models.}
  The second seed adds 100 to the first.}
  \label{tab:supp_models}
  \scriptsize
  \setlength{\tabcolsep}{4pt}
  \begin{tabular}{@{}lllll@{}}
    \toprule
    Model & Checkpoint & Video & Sampling & Seeds \\
    \midrule
    GEN3C & GEN3C-Cosmos-7B & 121 frames, 24\,fps, 1280$\times$704 & 35 steps, guidance 1 & 1, 101 \\
    Uni3C & Uni3C on Wan2.1-I2V-14B-720P & 81 frames, 16\,fps, 800$\times$448 & 40 steps, guidance 5 & 1024, 1124 \\
    RealCam-I2V & RealCam-I2V on CogVideoX1.5-5B & 81 frames, 16\,fps, 1360$\times$768 & 50 steps, guidance 5 (text), 1 (camera) & 1234, 1334 \\
    SANA-WM & SANA-WM bidirectional, LTX-2 refiner & 480 frames, 16\,fps, 1280$\times$704 & 60 steps, guidance 5, 3 refiner steps & 42, 142 \\
    SolarWM & SolarWM-5B, distilled stage 2 & 81 frames, 16\,fps, 864$\times$480 & 4 steps & per object, +100 \\
    \bottomrule
  \end{tabular}
\end{table*}

\paragraph{Camera trajectory}
Every model receives the same kind of trajectory, a circle around a point straight ahead of the input camera. This circle approximates the orbit around the object described in the main paper.
The camera starts at the input view, moves to its right and always looks at that point.
The circle is centered on the point, so its radius equals the distance from the input camera to the point.
For the rendered preview, GEN3C and Uni3C each use their own default depth estimator.
GEN3C uses MoGe~\cite{wang2025moge} and sets the radius to the median depth of the input image.
Uni3C uses Depth Pro~\cite{bochkovskii2025depthpro} and sets it to the median depth of the object.
For RealCam-I2V, SANA-WM and SolarWM, the radius is about 7 in the units of their pose input.

\paragraph{Orbit speed}
Four of the models make a video of about 5\,s and receive the full orbit within it, at about 72$^\circ$ per second.
SANA-WM receives it over 30\,s, at 12$^\circ$ per second, the rotation speed limit of the camera trajectories in its own benchmark~\cite{zhu2026sanawm}.
The pose file given to RealCam-I2V places its 81 poses 4.44$^\circ$ apart, so its trajectory ends at 355.6$^\circ$ instead of 360$^\circ$.
The graded angles, 45$^\circ$ to 180$^\circ$, lie well inside every trajectory.
\Cref{tab:supp_paths} gives the trajectory of each model.

\begin{table}[!ht]
  \centering
  \caption{\textbf{Commanded camera trajectory of each model.}
  The radii 7.0 and 7.03 are in the units of the model's pose input.}
  \label{tab:supp_paths}
  \footnotesize
  \setlength{\tabcolsep}{3pt}
  \begin{tabular}{@{}lccccc@{}}
    \toprule
    Model & Frames & Per frame & Speed & Total angle & Radius \\
    \midrule
    GEN3C & 121 & 3.0$^\circ$ & 72$^\circ$/s & 360$^\circ$ & image depth \\
    Uni3C & 81 & 4.5$^\circ$ & 72$^\circ$/s & 360$^\circ$ & object depth \\
    RealCam-I2V & 81 & 4.44$^\circ$ & 71$^\circ$/s & 355.6$^\circ$ & 7.0 \\
    SANA-WM & 480 & 0.75$^\circ$ & 12$^\circ$/s & 360$^\circ$ & 7.03 \\
    SolarWM & 81 & 4.5$^\circ$ & 72$^\circ$/s & 360$^\circ$ & 7.03 \\
    \bottomrule
  \end{tabular}
\end{table}

\section{Metric Details}
\label{supp:judges}

This section gives the judge settings and inputs for the two metrics of the main paper, and an example.

\paragraph{Judge settings}
Images larger than 960 pixels on their longer side are scaled down to 960.
Each reply may be up to 2,400 tokens long, or 1,600 for the EVF background score.
Every reply ends with its score as an integer on the last line.
If this line is missing, the judge is asked once more with a short format reminder, and that reply is used.

\paragraph{Judge inputs}
For RVF, the judge receives the reference view first and the generated view second.
Neither of the two EVF calls shows the judge a reference view or the input image.
The object call receives the generated view, the camera angle and the object's expectation for that angle.
The expectation also states which side of the object the input image shows.
The background call receives the same view, the camera angle and the background description of the object.
This description states the kind of scene, the ground, the light and the weather.

\begin{figure*}[t]
  \centering
  \includegraphics[width=\textwidth]{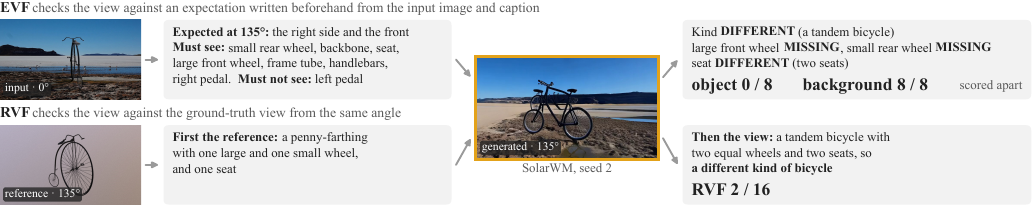}
  \caption{\textbf{RVF and EVF on one generated view.}
  SolarWM, seed 2, the penny-farthing at $135^\circ$.
  RVF and EVF both find a plain bicycle with two equal wheels and two seats in place of the penny-farthing. The main paper shows the same video at $90^\circ$.
  The boxes shorten the expectation and the judge's replies.}
  \label{fig:supp_judges}
\end{figure*}

\paragraph{Example}
\Cref{fig:supp_judges} shows both metrics on one view, and \cref{lst:penny} gives the full expectation that the EVF object call received for it.
Each part to be seen is marked with its source, the input image (PHOTO) or the caption (TEXT). KNOWLEDGE marks a part that every object of this kind has, such as the right pedal of a bicycle.

\begin{lstlisting}[style=prompt, caption={The expectation for the view in \cref{fig:supp_judges}.}, label={lst:penny}]
KIND: penny-farthing bicycle
START_SIDE: BACK, because the wide back of the seat is nearest and points away.
SYMMETRY: NONE
LOOK: dark metallic frame, large and small spoked wheels, skeletal open structure
COUNTS: 2 wheels ; 2 pedals
SIDE_NOW: right side and front, with the back on the left and the front on the right
MUST_SEE: small rear wheel (PHOTO): bottom far left ; backbone (PHOTO): center left ; seat (PHOTO): top center left ; large front wheel (TEXT): center right ; vertical frame tube (PHOTO): center right ; handlebars (PHOTO): top right ; right pedal (KNOWLEDGE): center right
MUST_NOT_SEE: left pedal
\end{lstlisting}

\section{Additional Examples}
\label{supp:examples}

\begin{figure*}[t]
  \centering
  \includegraphics[width=\textwidth]{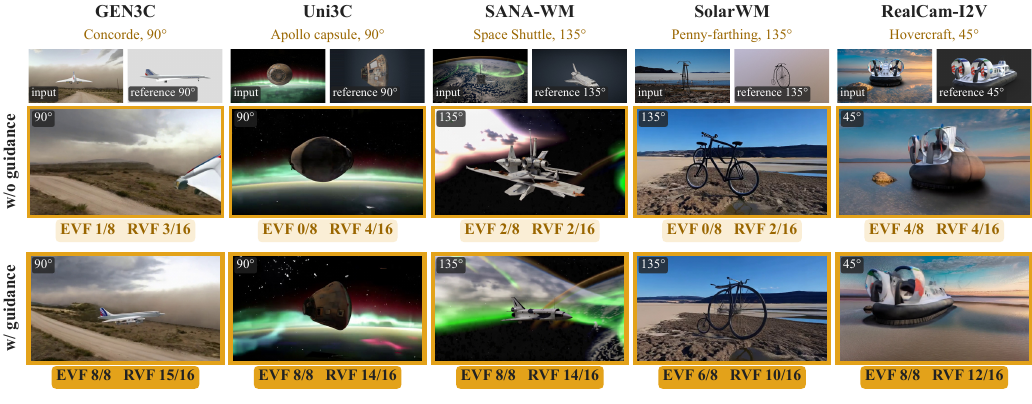}
  \caption{\textbf{3D guidance raises the EVF and RVF scores of unfamiliar objects.}
  Additional views from flagged unfamiliar videos, at the same angle without and with guidance.}
  \label{fig:supp_fixed}
\end{figure*}

\begin{figure*}[p]
  \centering
  \includegraphics[width=\textwidth]{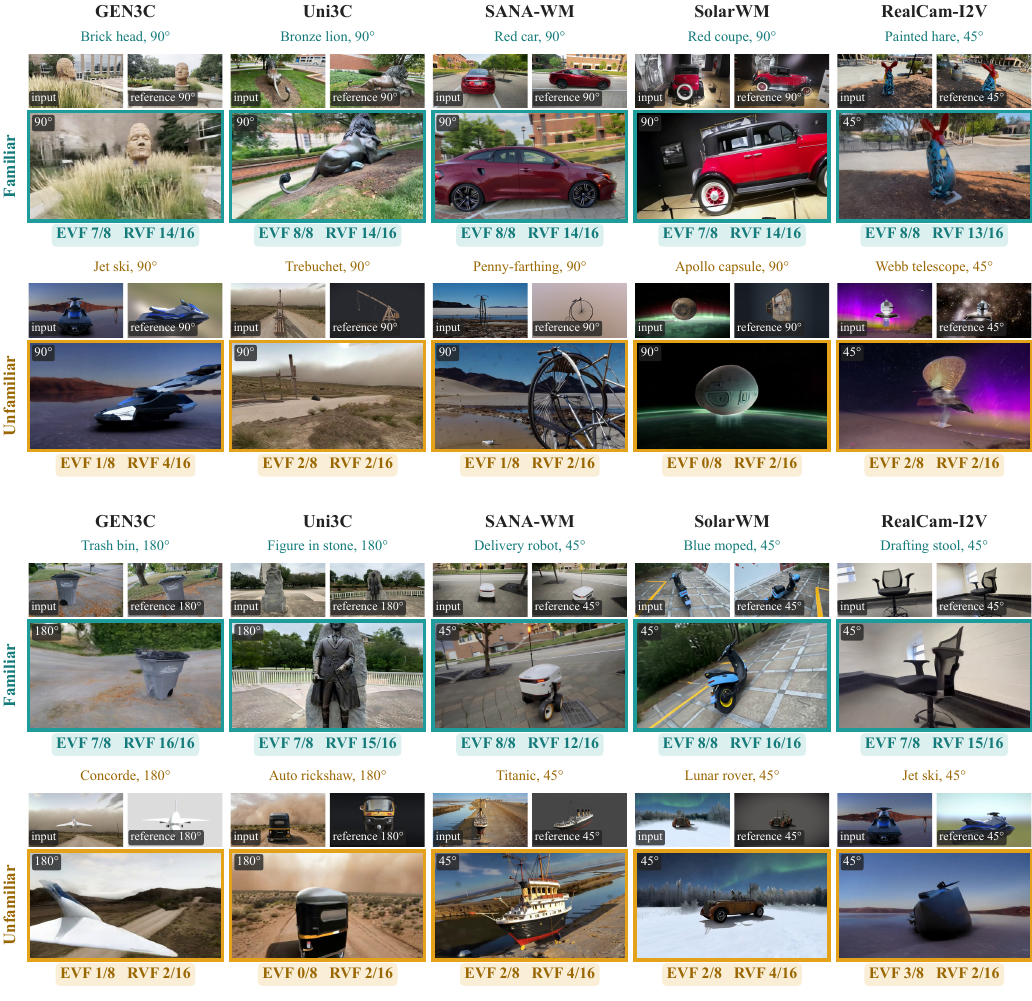}
  \caption{\textbf{EVF and RVF scores are higher for familiar objects and lower for unfamiliar ones.}
  Additional pairs, each a familiar and an unfamiliar object from the same model, seed and angle.}
  \label{fig:supp_kept_lost}
\end{figure*}

\Cref{fig:supp_fixed} gives additional examples of 3D guidance, each from a flagged unfamiliar video at the same angle without and with guidance.
Without guidance, every view scores below 6 of 8 on EVF and at most 4 of 16 on RVF.
With guidance, every view scores higher on both metrics, by 4 to 8 points on EVF and 8 to 12 on RVF.
\Cref{fig:supp_kept_lost} gives additional examples of the familiarity gap.
Each column pairs a familiar and an unfamiliar object from the same model, seed and angle.
Every familiar view shown scores at least 7 of 8 on EVF and 12 of 16 on RVF.
Every unfamiliar view scores at most 3 of 8 and 4 of 16.

\end{document}